\documentclass[11pt,a4paper]{article}

\usepackage[utf8]{inputenc}
\usepackage[T1]{fontenc}
\usepackage{lmodern}
\usepackage[margin=2.3cm]{geometry}
\usepackage{microtype}

\usepackage{amsmath,amssymb}
\usepackage{graphicx}
\usepackage{booktabs}
\usepackage{tabularx}
\usepackage{array}
\usepackage{makecell}
\usepackage{enumitem}
\usepackage[font=small,labelfont=bf]{caption}

\usepackage[authoryear,round]{natbib}
\PassOptionsToPackage{hyphens}{url}
\usepackage[colorlinks=true, linkcolor=blue, citecolor=blue, urlcolor=blue]{hyperref}
\usepackage{orcidlink}

\newcommand{\code}[1]{\texttt{\small #1}}
\newcommand{\botval}{\ensuremath{\bot}}
\let\origunderscore\_
\renewcommand{\_}{\origunderscore\allowbreak}
\newcolumntype{L}[1]{>{\raggedright\arraybackslash}p{#1}}
\newcolumntype{Y}{>{\raggedright\arraybackslash}X}

\title{From Open-World Ontologies to Runtime Assurance Contracts:\\
       An Event-Sourced Knowledge Graph Architecture}

\author{%
  Serhii Zabolotnii\,\orcidlink{0000-0003-0242-2234}%
  \thanks{Corresponding author. Email:
    \href{mailto:zabolotnii.serhii@csbc.edu.ua}{zabolotnii.serhii@csbc.edu.ua}.}%
}

\date{%
  \normalsize
  Cherkasy State Business College, Cherkasy, Ukraine
}

\begin{document}

\maketitle

\begin{abstract}
Moving from file exchange at BIM Stage~2 to Digital Twin Construction at ISO~19650 Stage~3 requires machine-interpretable schemas and enforceable decision rules. Modular construction ontologies rarely reach live site control due to four mismatches: monolithic ifcOWL reasoning latency; OWL's Open-World Assumption (OWA), which treats missing BIM properties and uninspected hidden works as non-violations; in-place updates that erase 4D history and push payment trust toward blockchains; and missing version-bound revocation after engineering design changes. We pair the four-layer TRACE framework with three-valued Runtime Assurance Contracts (RAC) in an event-sourced architecture, TRACE-aec-kg. A single Competency-Question-driven schema aligned with BOT, DiCon, QUDT, PROV-O, and a federated procurement namespace (\texttt{pkg:}) compiles into an operational property graph, an ISO~19650 Stage~3 OWL/SHACL/SKOS bundle, and an Apache Ossie OLAP model. Six non-compensatory gates evaluate requests over $\{\mathrm{PASS}, \mathrm{VIOLATION}, \mathrm{UNDETERMINED}\}$, blocking silent pass-through and expiring approvals across bounded topological DesignChange cascades. Across 20 probes on an IFC4 facility (Site Alpha), executed baselines authorize 10/14 unsafe or incomplete cases under OWL OWA, 12/14 under weighted scoring, 14/14 under structural SHACL shapes alone, and 6/14 under unversioned binary SHACL with 15 SPARQL rules; RAC authorizes none, matches 19/20 target verdicts ($\mathrm{ETC\_REPLAY} = 1.000$), and limits DC-2026-01 to 4/11 elements (held-out IfcEditBench: recall 0.693, precision 0.428, median 18). On a fixed-horizon ($H = 365$~days) Prozorro benchmark ($n = 3{,}095$, sealed test $n = 831$, 4.45\% positives), an auxiliary zero-token score (L2a) can prioritize human review but feeds no gate; its ranking (ROC-AUC $= 0.921$) is comparable to budget alone (0.918). Entity resolution makes 0/344 false contractor merges on the federated $n = 179$ slice.
\end{abstract}


\medskip
\noindent\textbf{Companion site:}
Project documentation and the TRACE publication series are maintained at \url{https://traces.solutions}.

\section{Introduction}
\label{sec:intro}

Construction execution produces a steady flow of heterogeneous project artifacts across contractors and software tools: Industry Foundation Classes (IFC) models, location-based 4D schedules, bills of quantities (BOQ), interim payment certificates (IPC), quality submittals, safety logs, requests for information (RFIs), and engineering change orders \citep{borrmann2018bim,sacks2020dtc}. At ISO~19650 Stage~2 maturity, teams exchange these records as federated file containers inside a Common Data Environment. Stage~3 and Digital Twin Construction require an object-level semantic substrate where software tools and AI agents can query cross-disciplinary dependencies and verify site constraints directly \citep{pauwels2017semantic,boje2020cdt}.

In a systematic review published in the \emph{Journal of Information Technology in Construction (ITcon)}, \citet{palihakkara2025review} synthesized 52 studies applying ontologies and Semantic Web technologies during construction execution. Their analysis tracks a shift away from monolithic \code{ifcOWL} conversions toward modular W3C Linked Building Data (LBD) vocabularies such as the Building Topology Ontology (\code{BOT}) and Digital Construction Ontologies (\code{DiCon}), alongside ten task-specific ontology groups covering code compliance, 4D scheduling, site safety, costing, resource allocation, site monitoring, constraint checking, defects, logistics, and design changes. Yet four barriers keep most ontology-driven tools at the prototype stage: poor reasoning scalability over full building models, sparse coverage of execution-stage cost and payment controls, limited handling of dynamic spatiotemporal changes, and the absence of built-in trust and immutability mechanisms in Semantic Web stores \citep[pp.~1223, 1232--1234]{palihakkara2025review}.

Placing large language model (LLM) agents or automated scripts on top of construction knowledge graphs turns these gaps into safety and financial hazards. Under open-world semantics, an agent querying an incomplete BIM model can read a missing fire-rating attribute or an unrecorded hidden-work inspection as compliance. A composite risk score can let matching unit prices and valid contract dates outweigh an open structural defect. Likewise, an automated natural language processing (NLP) pipeline that compiles building regulations straight into executable rules can slip unverified logic into the compliance core.

Advancing BIM Stage~3 and Digital Twin Construction therefore requires separating \emph{domain conceptualization} (ontologies) from \emph{operational authority and runtime assurance}. Building on the metrologically grounded TRACE framework \citep{zabolotnii2026a_trace} and the formal specification of Runtime Assurance Contracts (RAC) \citep{zabolotnii2026b_rac}, this study introduces an event-sourced, dual-projection knowledge graph architecture for construction execution (\code{TRACE-aec-kg}). Three research questions structure the work:
\begin{itemize}[leftmargin=*,itemsep=3pt]
  \item \textbf{RQ1 (Open-world versus three-valued construction gates):} How can modular LBD ontologies (\code{BOT}, \code{DiCon}, \code{QUDT}, \code{PROV-O}) be paired with closed-world, three-valued runtime gates $\{\text{PASS}, \text{VIOLATION}, \text{UNDETERMINED}\}$ so that incomplete BIM property sets, uninspected hidden works (\code{covered\_by}), and unverified entity alignments trigger explicit deferral instead of silent pass-through?
  \item \textbf{RQ2 (Event-sourced 4D digital twins versus static graphs and blockchains):} Can an append-only construction event log with reproducible \code{as-of} graph projection and hash-chained RAC evidence records (\code{ETC\_REPLAY}) provide \emph{as-planned} versus \emph{as-performed} time-travel and bounded topological design-change revocation (\emph{Approval Must Expire}) without distributed ledger overhead?
  \item \textbf{RQ3 (Model parsimony in construction analytics):} What share of execution-phase compliance, 4D safety, and contract-turbulence screening tasks can be handled at 0 LLM tokens (\code{L1} graph gates, with \code{L2a} calibrated machine learning as an auxiliary screening step) under the Computational Parsimony Ratio (\code{CPR}), reserving local schema-guided LLMs (\code{L2b}) strictly for unstructured text?
\end{itemize}

The paper proceeds as follows. Section~\ref{sec:background} diagnoses five structural gaps in the ontology literature reviewed by \citet{palihakkara2025review}. Section~\ref{sec:architecture} defines the \code{TRACE-AEC} architecture, Linked Data federation boundary, and six non-compensatory RAC gates. Section~\ref{sec:implementation} details the \code{TRACE-aec-kg} reference implementation, including its IfcOpenShell-backed ISO~10303-21 parser and dual export compilers. Section~\ref{sec:evaluation} reports the 20-probe mechanism study on an IFC4 facility (\code{Site Alpha}), external cascade validation on \code{IfcEditBench}, and empirical evaluations on Ukrainian Prozorro construction contracts ($n = 3{,}095$ fixed-horizon v2 benchmark and $n = 179$ federated ER/PII slice). Section~\ref{sec:discussion} discusses practical boundaries and threats to validity, and Section~\ref{sec:conclusions} concludes.

\section{Research Background and Structural Gaps}
\label{sec:background}

To ground the architectural design, we examine the core and domain ontology families catalogued by \citet{palihakkara2025review} from the standpoint of runtime decision assurance. Five structural gaps appear when Semantic Web formalisms act directly as execution-phase decision engines.

\subsection{Monolithic TBox Bloat and Hot-Path Reasoning Overhead}

Early linked-data efforts in construction translated the EXPRESS schema of IFC directly into OWL2 Description Logic (\code{ifcOWL}) \citep{beetz2008ifcowl,pauwels2016ifcowl}. Because \code{ifcOWL} preserves deeply nested STEP indirections for geometry, property sets, and relationships, general-purpose DL reasoners such as Pellet and HermiT incur high latency on full building models and cannot absorb high-frequency sensor streams in digital twins \citep[p.~1233]{rasmussen2020bot,palihakkara2025review}. The W3C LBD community reduced schema complexity through small, orthogonal vocabularies: \code{BOT} for zones, elements, and interfaces \citep{rasmussen2020bot}, modular product and property extensions (\code{PRODUCT}, \code{PROPS}), \code{TUBES} (\code{TSO}) for interconnected building service systems \citep{pauen2021tubes}, and \code{DiCon} for multi-context construction workflows aligned with \code{PROV-O}, \code{OWL-Time}, \code{QUDT}, and \code{SSN/SOSA} \citep{zheng2021dicon}.

Modular vocabularies simplify data exchange, yet current agentic workflows introduce the opposite inefficiency by routing routine compliance and quantity checks through general-purpose LLMs or unconstrained Text-to-SPARQL and Text-to-Cypher prompts. Generative inference uses far more energy per query than task-specific classification or extractive models \citep{luccioni2024power}, adds latency, and breaks exact reproducibility. Under TRACE, component selection follows \textbf{Model Parsimony} and is measured by the \textbf{Computational Parsimony Ratio (\code{CPR})}: the resource cost of the most economical model class that meets the written adequacy requirement divided by the cost of the deployed component ($\mathrm{CPR} = 1$ indicates right-sized selection; $\mathrm{CPR} \ll 1$ indicates avoidable overhead) \citep{zabolotnii2026a_trace}.

\subsection{The Open-World Assumption and Silent \texorpdfstring{\code{UNDETERMINED}}{UNDETERMINED} Pass-Through}

Most safety, scheduling, and code-checking prototypes reviewed in \citet[Tables~1, 4, and~8]{palihakkara2025review} encode domain rules in SWRL and evaluate them with OWL DL reasoners \citep[e.g.,][]{zhang2015jha,abanda2017bim,zheng2022fpbo}. OWL adopts the Open-World Assumption: a statement that cannot be inferred from asserted triples is unknown, not false. In document retrieval, open-world semantics is harmless. In construction authorizations, OWA creates a silent failure mode. If an authoring tool exports a fire-compartment partition wall (\code{IfcWallStandardCase}) without its \code{FireRating} property, or if a screed layer (\code{EL-SCREED-101}) physically covers a waterproofing membrane (\code{EL-WP-101} via the \code{covered\_by} relation of \citealp{han2015sequencing}) with no inspection submittal in the graph, an open-world reasoner derives no contradiction. Silence passes downstream as clearance.

\citet{soman2020linkont} recognized this limitation in look-ahead scheduling and moved constraint checking (\code{LinkOnt}) from OWL axioms to the Shapes Constraint Language (SHACL), which validates data graphs under closed-world constraints. Binary SHACL reports (\code{sh:conforms true/false}), however, merge two operationally distinct states into a single bucket:
\begin{enumerate}[leftmargin=*,itemsep=2pt]
  \item a \textbf{proven breach (\code{VIOLATION}, 0)}, such as an evacuation stair clear width of 1050\,mm below the 1200\,mm threshold of ISO~21542 \citep{shi2017accessibility} or a claimed payment unit in $\text{m}^2$ against a contracted BOQ line in $\text{m}^3$; and
  \item \textbf{epistemic incompleteness (\code{UNDETERMINED}, \botval)}, such as an uninspected hidden element, an unverified contractor identity across federated software silos, or an omitted BIM property set.
\end{enumerate}

Proven breaches require immediate rejection (\code{stop}). Epistemic incompleteness requires targeted evidence collection or engineering review (\code{defer} or \code{escalate}). Treating \botval\ as \code{PASS} compromises safety; treating \botval\ as a hard breach without flagging missing evidence floods site personnel with undifferentiated error logs.

\subsection{Static Graph Snapshots versus Event-Sourced 4D Twins and Blockchain Workarounds}

Construction projects evolve continuously. \citet[pp.~1219, 1229]{palihakkara2025review} note that most BIM ontologies evaluate a static snapshot of the facility, overlooking spatiotemporal hazard interactions (\code{SafeCon}, \citealp{johansen2023safecon}) and the divergence between \emph{as-planned} models and \emph{as-built} or \emph{as-performed} site states (\code{BIM2TWIN}, \citealp{schlenger2022bim2twin}; \code{COGITO}, \citealp{katsigarakis2022cogito}). When triples in a graph store are overwritten in place (\code{DELETE/INSERT} or \code{SET}), the historical state on the date an interim payment was certified or a delay claim arose (\code{Claim4D-Onto}, \citealp{guevremont2021claim4d}) is lost.

Execution-stage cost management and payment verification remain underrepresented in ontology research. Reviewing commercial workflows such as the linked-data billing container of \citet{sigalov2021billing}, \citet[p.~1232]{palihakkara2025review} conclude that blockchain is better suited than Semantic Web technologies for commercial management because Semantic Web stores ``lack built-in mechanisms for trust, immutability and automated execution.'' Within single-owner or public-procurement construction governance, deploying distributed consensus ledgers solely for append-only auditability and payment checks adds heavy consensus overhead without solving data-entry trust. An \textbf{event-sourced knowledge graph}, which appends immutable domain events to a log, materializes \code{as-of} projections, and chains every gate verdict with SHA-256 hashes, provides tamper-evident audit logs and exact historical replay ($\mathrm{ETC\_REPLAY} = 1.0$) on standard infrastructure.

\subsection{Unsupervised NLP Rule Extraction and Score-Only Alignment (\emph{Learned L1})}

To reduce manual knowledge engineering, several AEC studies apply NLP and automated ontology matchers to regulatory texts and accident databases. \citet{zheng2022fpbo} use statistical extraction, semantic clustering, and unsupervised alignment to translate Chinese fire-protection codes into executable compliance checks (\code{FPBO}); \citet{shen2022safety} and \citet{huitzil2022smartnorms} propose related NLP-driven rule pipelines. In safety risk aggregation (\code{SHE}), \citet{farghaly2022safety} align their domain ontology with \code{ifcOWL} using \code{Alignment-Maker} at a 75\% similarity threshold before manual cleanup \citep[p.~1219]{palihakkara2025review}.

In the RAC taxonomy, letting a statistical or generative component (\code{L2b}) write directly into the normative rule base (\code{L1}) or merge legal contractors and BIM-to-BOQ entities solely because a similarity score exceeds 0.75 violates \textbf{Separation of Authority (Invariant \code{I1})} and instantiates the \textbf{Score-Only Permission anti-pattern} \citep[Eq.~5]{zabolotnii2026b_rac}. If an LLM or fuzzy matcher authors its own verification anchor (\emph{design-time Learned L1}), extraction errors silently become rules enforced by the compliance checker. Under TRACE, NLP extraction may only propose candidate clauses or entity matches with verbatim source quotes; promotion into \code{L1} requires human sign-off (\code{L4}) and mints a new cryptographic \code{rule\_version}.

\subsection{Engineering Design Changes Without Approval Expiry}

\citet{pilehchian2015changes} formulated a graph-based ontology to classify multidisciplinary design changes (\emph{object-oriented}, \emph{adaptation-oriented}, and \emph{integration-oriented}) and trace spatial and analytical dependencies across BIM elements \citep[p.~1223]{palihakkara2025review}. Existing construction ontologies, however, do not tie design-change dependency graphs to the validity of previously issued operational approvals. If a structural engineer upsizes a primary Level~2 steel girder (\code{EL-BEAM-201}) to support heavier medical equipment, any prior payment sign-off, weld submittal clearance, or agent session mandate bound to the pre-change structural subgraph becomes stale. Without \textbf{Evidence Continuity (Invariant \code{I5}, \emph{Approval Must Expire})}, stale approvals remain executable in procurement and site-control systems.

\section{The TRACE-AEC Architecture and Runtime Assurance Contract}
\label{sec:architecture}

\begin{figure}[tbp]
  \centering
  \includegraphics[width=\linewidth]{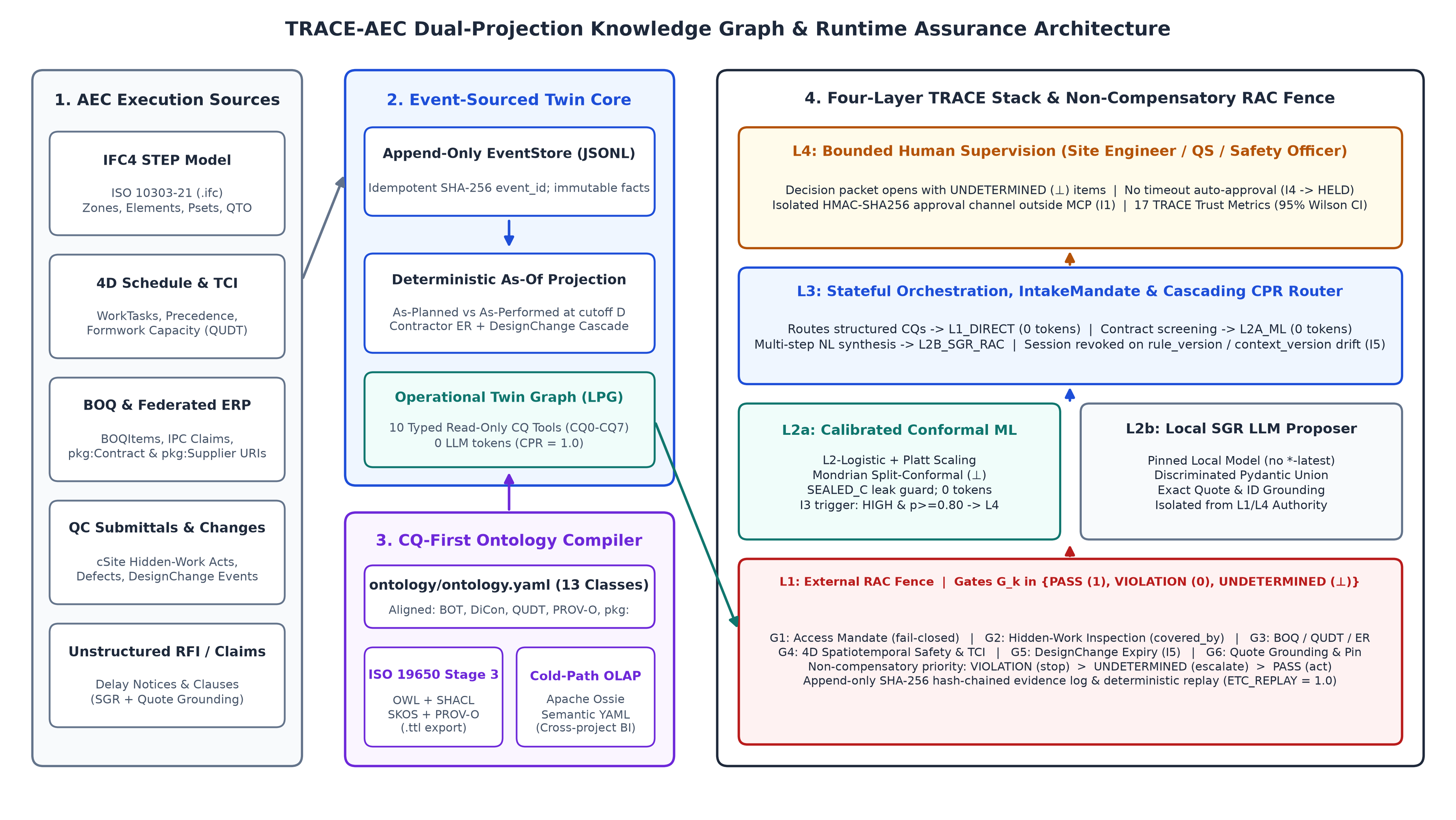}
  \caption{TRACE-AEC dual-projection knowledge graph and four-layer runtime assurance architecture.}
  \label{fig:arch}
\end{figure}

Figure~\ref{fig:arch} shows the \code{TRACE-AEC} reference architecture, which addresses these five gaps while preserving interoperability with ISO~19650 Stage~3 and W3C Linked Building Data vocabularies.

\subsection{CQ-First Dual-Projection Ontology Kernel and Federation Boundary}

Instead of importing \code{ifcOWL} into an operational triple store, \code{TRACE-AEC} treats the ontology as a compact, version-pinned \textbf{contract of meaning} (\code{ontology/ontology.yaml}) derived strictly from Competency Questions (\code{CQ0--CQ7}, \citealp{uschold1996ontologies}). Every class, required property, cardinality bound, and business metric exists only if at least one operational competency question requires it.

To avoid creating a new monolith across enterprise and engineering silos, we separate two repositories across a \textbf{Linked Data federation boundary}:
\begin{enumerate}[leftmargin=*,itemsep=2pt]
  \item \textbf{Enterprise Procurement Graph (\code{pkg:} namespace, \code{TRACE-procurement-kg}):} governs multi-ERP vendor master records, corporate tax identifiers, framework contracts, and purchase orders across all commodity categories; and
  \item \textbf{Construction Execution Twin Graph (\code{aec:} namespace, \code{TRACE-aec-kg}):} governs spatial topology (\code{Zone} aligned with \code{bot:Zone}), physical components (\code{BuildingElement} aligned with \code{bot:Element} and W3C \code{PRODUCT/PROPS}), 4D execution packages (\code{WorkTask} aligned with \code{dicon:Activity} and \code{OWL-Time}), temporary site works (\code{TemporaryResource} aligned with \code{TCI}, \citealp{schlachter2022tci}), quantity/cost lines (\code{BOQItem} with strict \code{QUDT} units), interim payment claims (\code{PaymentCertificate}), inspections (\code{QualitySubmittal} aligned with \code{cSite}, \citealp{farghaly2024csite}), non-conformances (\code{Defect}), engineering revisions (\code{DesignChange}), grounded delay notices (\code{DelayClaim} aligned with \code{Claim4D-Onto}), and source containers (\code{Document} aligned with \code{prov:Entity}).
\end{enumerate}

Commercial nodes in \code{TRACE-aec-kg} (\code{Contractor} and \code{ContractRef}) hold stable URI pointers (\code{pkg\_supplier\_uri} and \code{pkg\_contract\_uri}) into the \code{pkg:} namespace instead of duplicating ERP schemas. From the single \code{ontology.yaml} file (hashed together with the access policy and the gate source code into \code{rule\_version}), compilers generate three synchronized artifacts:
\begin{itemize}[leftmargin=*,itemsep=2pt]
  \item \textbf{Hot-path operational property graph} (in-memory or Neo4j LPG) queried exclusively through ten typed read-only tools (0 LLM tokens, $\mathrm{CPR} = 1.0$);
  \item \textbf{ISO~19650 Stage~3 semantic bundle (\code{.ttl})} containing OWL classes with \code{rdfs:subClassOf} alignments to \code{bot:}, \code{dicon:}, \code{prov:}, and \code{pkg:}, SKOS lexical labels, and closed-world SHACL \code{NodeShape} constraints; and
  \item \textbf{Cold-path OLAP semantic model (\code{Apache Ossie YAML})} exposing curated SQL metrics (\code{boq\_certified\_completion\_ratio}, \code{schedule\_delay\_days\_total}, \code{open\_critical\_defects\_count}, \code{design\_change\_invalidated\_items}) for cross-project portfolio governance.
\end{itemize}

Table~\ref{tab:mapping} maps the ten domain ontology categories and core schemas from \citet{palihakkara2025review} onto the four TRACE layers and RAC gates.

\begin{table}[tbp]
  \centering
  \caption{Mapping of AEC ontology families from \citet{palihakkara2025review} onto the TRACE-AEC architecture.}
  \label{tab:mapping}
  \scriptsize
  \setlength{\tabcolsep}{3.5pt}
  \renewcommand{\arraystretch}{1.15}
  \begin{tabularx}{\textwidth}{@{}L{2.35cm} L{2.55cm} Y L{1.85cm} Y@{}}
    \toprule
    \textbf{AEC Ontology Category} & \textbf{Representative Schemas \& Standards} & \textbf{Role in \code{TRACE-aec-kg}} & \textbf{TRACE Layer \& Budget} & \textbf{Enforcing RAC Gate / Mechanism} \\
    \midrule
    Core Building Topology (\S4.2.1--4.2.2, \S4.2.5) & \code{BOT}, \code{PRODUCT}, \code{PROPS}, \code{TSO} (replaces runtime \code{ifcOWL}) & \code{Zone} and \code{BuildingElement} nodes extracted from ISO~10303-21 IFC4 STEP containers & \code{L1} (0 tokens) & Closed-world SHACL checks + \code{prov:Entity} SHA-256 provenance \\
    Workflow, Time, Units \& Twin Core (\S4.2.3, \S4.4) & \code{DiCon} (\code{PROV-O}, \code{OWL-Time}, \code{QUDT}), \code{BIM2TWIN}, \code{COGITO} & Event-sourced \emph{as-planned} vs.\ \emph{as-performed} projection at cutoff \code{as\_of} & \code{L1} (0 tokens) & \code{ETC\_REPLAY} hash-chained audit \& temporal cutoff filtering \\
    Physical Sequencing \& Visibility (\S4.3.2) & Relationship Ontology (\citealp{han2015sequencing}: \code{covered\_by}, \code{embedded\_in}, \code{supported\_by}) & Prerequisite traversal before closing or paying covering elements & \code{L1} (0 tokens) & \code{G\_hidden\_work\_inspection} (\botval\ if uninspected; 0 if open defect) \\
    Costing, QTO \& Billing (\S4.3.4) & \code{NRM 1} Cost Ontology, Billing Model \citep{sigalov2021billing} + \code{pkg:} bridge & Three-way match (\code{BIM QTO} vs.\ \code{BOQItem} vs.\ \code{PaymentCertificate}) + federated \code{pkg:} URIs & \code{L1} (0 tokens) + \code{L2a} (0 tokens) & \code{G\_boq\_payment\_reconciliation} (\code{QUDT} match, cumulative ceiling, ER check) \\
    Construction Safety \& Constraints (\S4.3.1, \S4.3.6, \S4.3.8) & \code{SafeCon} \citep{johansen2023safecon}, \code{LinkOnt} SHACL \citep{soman2020linkont}, \code{TCI/LBS} & 4D vertical overlap (\code{struck-by}), elevation fall-protection check, and formwork peak capacity & \code{L1} (0 tokens) & \code{G\_4d\_spatiotemporal\_safety} (0 on vertical clash/overload; \botval\ on unverified protection) \\
    Regulatory Code Checking (\S4.3.3) & \code{FPBO} \citep{zheng2022fpbo}, Regulations Ontology, ISO~21542 & Executable width and fire-compartment rules; missing BIM properties raise \botval\ instead of OWA pass & \code{L1} execution + \code{L4} rule sign-off & \code{G\_hidden\_work\_inspection} / code gate + ban on unreviewed \emph{Learned L1} \\
    Site Monitoring, Submittals \& Defects (\S4.3.7, \S4.3.10) & \code{cSite}/\code{CPPC} \citep{farghaly2024csite}, Defect Domain Ontology & Lifecycle of \code{QualitySubmittal} and \code{Defect} events controlling element readiness & \code{L1} (0 tokens) + Cold-Path Ossie & Blocking \code{VIOLATION} on unresolved critical defects \\
    Design Changes \& 4D Delay Claims (\S4.3.2, \S4.3.5) & Design Changes \citep{pilehchian2015changes}, \code{Claim4D-Onto} \citep{guevremont2021claim4d} & Dependency propagation bumping \code{context\_version}; SGR extraction of RFI/claim texts & \code{L1} + \code{L2a} + \code{L2b} (local Ollama SGR) & \code{G\_design\_change\_expiry} (\emph{Approval Must Expire}, \code{I5}) \& \code{G\_extraction\_grounding} \\
    \bottomrule
  \end{tabularx}
\end{table}

\subsection{Formal Runtime Assurance Contract and Five Invariants}

Following \citet{zabolotnii2026b_rac}, a Runtime Assurance Contract over the construction digital twin is a tuple $\mathcal{C} = (\mathcal{Z}, \Delta, \mathcal{G}, \Phi, \mathcal{H}, \mathcal{E})$, where $z_t \in \mathcal{Z}$ is the versioned execution state at step $t$, $\Delta = \{\text{act}, \text{escalate}, \text{defer}, \text{stop}\}$ is the set of admissible authority transitions, $\mathcal{G} = \{G_1, \dots, G_6\}$ is a family of mandatory deterministic gates with three-valued outputs $G_k(z_t, u_t) \in \{1, 0, \bot\}$ (\code{PASS}, \code{VIOLATION}, \code{UNDETERMINED}), $\Phi$ is the non-compensatory transition policy, $\mathcal{H}$ represents bounded human engineering supervision capacity, and $e_t \in \mathcal{E}$ is the cryptographic evidence record.

In contrast to score-only permission rules of the form $\sum_i w_i s_i(z_t, u_t) \ge \tau$ \citep[Eq.~5]{zabolotnii2026b_rac}, the transition policy $\Phi$ enforces strict non-compensatory dominance:
\begin{equation}
  \Phi(z_t, u_t) =
  \begin{cases}
    \text{stop} & \text{if } \exists k : G_k(z_t, u_t) = 0 \text{ (VIOLATION)}, \\
    \text{escalate} & \text{if } (\forall k : G_k \neq 0) \land (\exists k : G_k(z_t, u_t) = \bot \text{ (UNDETERMINED)}), \\
    \text{act} & \text{if } \forall k : G_k(z_t, u_t) = 1 \text{ (PASS)}.
  \end{cases}
  \label{eq:rac-policy}
\end{equation}

Soft predictions from statistical models (\code{L2a}) or language models (\code{L2b}) can prioritize human queues or trigger additional verification, yet no confidence score can promote $0$ or $\bot$ to $\text{act}$. Five runtime invariants govern the contract:
\begin{itemize}[leftmargin=*,itemsep=3pt]
  \item \textbf{I1 (Separation of authority):} Gate evaluation, caller role resolution, and audit logging execute in host code outside the prompt and tool-argument control of any LLM agent. The Model Context Protocol (MCP) surface exposes read-only query tools plus a two-phase \code{propose\_action} ticket creator (\code{PENDING\_L4}), with zero \code{approve} or \code{commit} methods.
  \item \textbf{I2 (Non-compensatory fail-closed semantics):} Missing BIM property sets, uninspected \code{covered\_by} elements, unquantified delay claims, and unreviewed contractor entity-resolution pairs evaluate to $\bot$ (\code{UNDETERMINED}), never \code{PASS}.
  \item \textbf{I3 (Confidence asymmetry):} Low model confidence justifies deferral, whereas high statistical risk at high confidence (\code{HIGH\_RISK} with calibrated probability $p \ge 0.80$ in \code{L2a}) routes the contract to \code{L4} human review instead of autonomous sanction.
  \item \textbf{I4 (Oversight viability):} Reviewer throughput $\mathcal{H}$ is finite and tracked via the Review Burden Index (\code{RBI}), Override Rate (\code{OvR}), and Signal-to-Noise Ratio (\code{SNR}). Tickets exceeding their service-level deadline transition to \code{HELD} and are never auto-approved on timeout.
  \item \textbf{I5 (Evidence continuity and \emph{Approval Must Expire}):} Every evidence record $e_t$ binds the decision to $(\code{rule\_version}, \code{context\_version}, \code{package\_version}, \code{as\_of}, \code{log\_length})$ inside an append-only SHA-256 hash chain. A session mandate expires when the ontology, access policy, or gate code (\code{rule\_version}) or the projected graph state (\code{context\_version}) changes. An uncommitted \code{L4} approval expires when \code{rule\_version} changes or any new event enters the log (\code{log\_version}), so a backdated \code{DesignChange} cannot slip past it.
\end{itemize}

\begin{figure}[tbp]
  \centering
  \includegraphics[width=\linewidth]{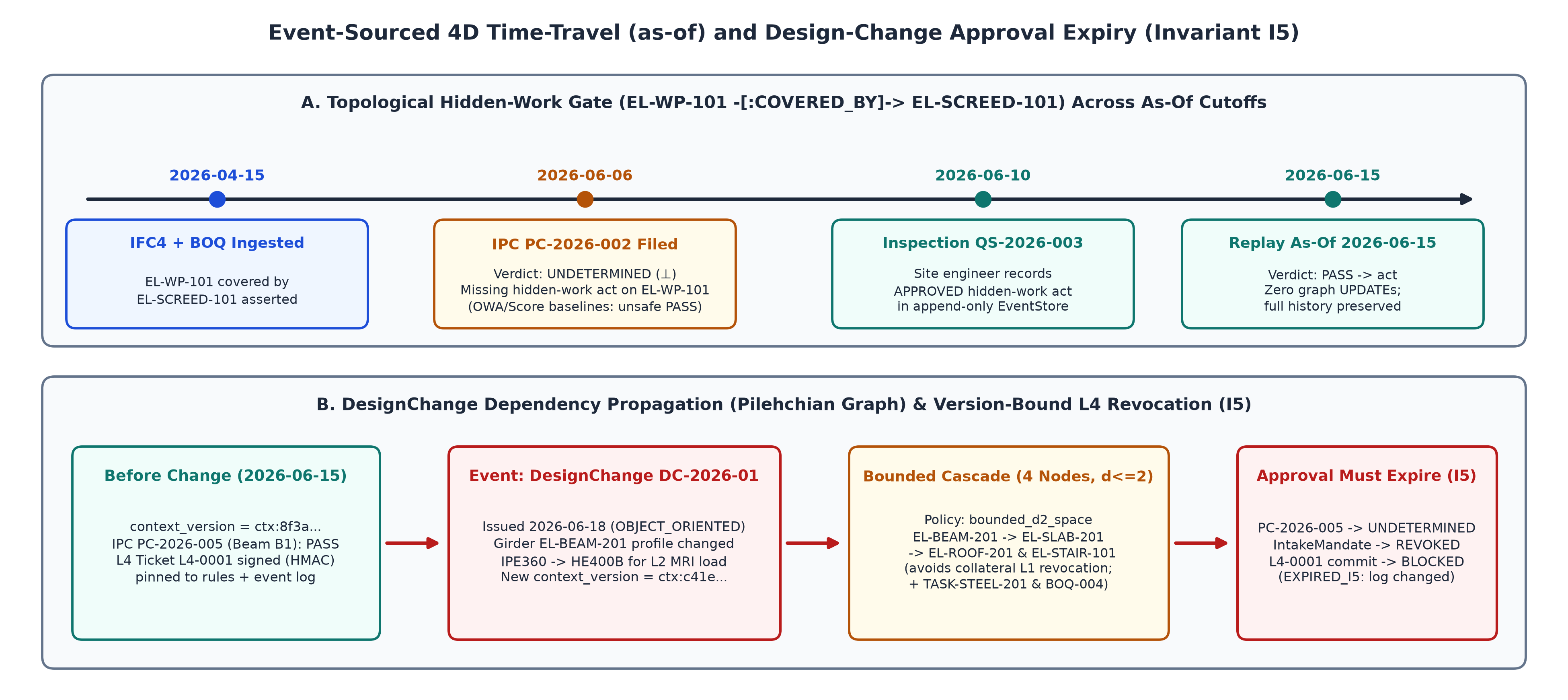}
  \caption{Event-sourced 4D time-travel (\code{as-of}) on hidden works and topological \code{DesignChange} approval expiry (\code{I5}) on Site Alpha.}
  \label{fig:timeline}
\end{figure}

Figure~\ref{fig:timeline} depicts how event-sourced \code{as-of} projection and Invariant \code{I5} operate across time on hidden works and structural design changes.

\section{Reference Implementation: \texorpdfstring{\code{TRACE-aec-kg}}{TRACE-aec-kg}}
\label{sec:implementation}

We implemented the architecture in \code{TRACE-aec-kg}, a cross-platform Python~3.11+ package that requires no cloud LLM APIs.

\subsection{IfcOpenShell-Backed ISO~10303-21 Parser and Event-Sourced Twin Projection}

To avoid the memory and reasoning footprint of full \code{ifcOWL} graphs, \code{ifc\_parser.py} reads ISO~10303-21 STEP Physical Files (\code{.ifc}) directly into normalized domain events while recording the raw STEP line and SHA-256 digest of the IFC file as a \code{prov:Entity} (\code{DocumentRegistered}). \code{IfcOpenShell} serves as the primary backend, paired with a pure-Python STEP fallback parser that reproduces identical event output on the reference fixture when native binaries are absent. The parser extracts the spatial hierarchy (\code{IfcProject}, \code{IfcBuildingStorey} mapped to \code{Zone} with elevation and vertical shaft/stack tags), spatial containment (\code{IfcRelContainedInSpatialStructure}), and all physical \code{IfcElement} subclasses (excluding \code{IfcFeatureElement} and \code{IfcVirtualElement}, while retaining MEP, furniture, and proxy elements alongside structural components under unique \code{name\_unique} identifiers paired with \code{GlobalId}). It also reads instance and inherited type property sets (\code{IfcPropertySet} / \code{IfcRelDefinesByType}, including \code{FireRating}, \code{IsFireCompartment}, \code{ClearWidthMm}, \code{IsEvacuationRoute}, \code{LoadBearing}) together with base quantities (\code{IfcElementQuantity}) whose \code{QUDT} units are resolved from \code{IfcUnitAssignment} and explicit quantity units. For reproducibility, \code{benchmarks/ifc\_parser\_validation.py} cross-validates both readers against direct \code{ifcopenshell.util} queries across five open IFC2X3 and IFC4 models, confirming exact agreement on \code{GlobalId} element sets, \code{(GlobalId, name, value, unit)} quantity multisets, \code{FireRating} counts, zero duplicate IDs, and zero undecoded \verb|\X2\| strings.

All observations enter an append-only JSONL \code{EventStore} (\code{events.py}) keyed by content-addressed SHA-256 \code{event\_id} hashes, which guarantees idempotent re-ingestion (0 duplicate events on repeated runs). Calling \code{project\_state(store, as\_of=D)} (\code{project.py}) reconstructs the full digital twin state at date \code{D}:
\begin{enumerate}[leftmargin=*,itemsep=3pt]
  \item \textbf{Temporal \emph{as-planned} versus \emph{as-performed} filtering:} task starts, completions, defects, quality submittals, and payment certificates occurring after cutoff \code{D} are excluded without mutating stored records.
  \item \textbf{Deterministic Contractor Entity Resolution (\code{resolve.py}):} vendor records from site ERP, Prozorro tenders, and BIM~360 submittals are resolved during projection. Records sharing a normalized tax code (Ukrainian 8-digit EDRPOU or European VAT) merge into a golden \code{Contractor} linked to {\small\nolinkurl{https://procurement-kg.local/supplier/SUP-{tax_id}}}. Records with distinct non-empty tax codes \textbf{never} merge, regardless of lexical similarity. Pairs where one source lacks a tax ID (e.g., ``Nordic Facade Systems'' in a BIM~360 submittal log versus ``Nordic Facade Systems AB'' in ERP) remain separate and populate \code{unresolved\_er\_pairs} (\code{PENDING\_L4}) until a signed human \code{ContractorERReviewed} event enters the log. For public-procurement privacy compliance, 10-digit natural-person tax IDs and personal names of individual entrepreneurs (FOP) undergo SHA-256 pseudonymization (\code{FOP-\{10-hex\}}) at ingestion.
  \item \textbf{Bounded Topological \code{DesignChange} Propagation:} when an open \code{DesignChangeIssued} event targets root element $E_0$, breadth-first traversal (\code{cascade\_closure}) follows physical host, connection, and space-boundary dependency edges (\code{SUPPORTED\_BY}, \code{COVERED\_BY}, \code{EMBEDDED\_IN}, \code{CONNECTED\_TO}, \code{BOUNDED\_BY}) up to a configurable hop limit (default policy \code{bounded\_d2\_space}, depth $\le 2$). This computes the impacted element closure and linked \code{WorkTask} and \code{BOQItem} sets, then updates the canonical \code{context\_version} hash without triggering building-wide collateral revocations.
\end{enumerate}

\subsection{Six Non-Compensatory L1 Gates and Cryptographic Audit Replay}

Every call through the guarded CLI (\code{aec ask --guarded}), \code{L3} orchestrator, or MCP server wraps the underlying read-only tool in \code{evaluate\_guarded\_call} (\code{assurance.py}), running six gates:
\begin{itemize}[leftmargin=*,itemsep=2pt]
  \item \textbf{\code{G\_access\_mandate}:} denies calls lacking a server-supplied \code{CallerMandate}, rejects control-plane override keys injected into tool arguments (\code{role}, \code{allowed\_projects}, \code{approval\_token}, \code{operator\_secret}), restricts unauthenticated \code{guest} callers to glossary introspection (\code{lookup\_semantic\_term}), and enforces project-level scope on \code{site\_engineer} and \code{safety\_officer} roles.
  \item \textbf{\code{G\_hidden\_work\_inspection}:} traverses \code{COVERED\_BY}, \code{EMBEDDED\_IN}, and \code{SUPPORTED\_BY} prerequisites. Open defects or rejected submittals yield \code{VIOLATION}; missing \code{APPROVED} submittals on hidden prerequisites (or omitted mandatory fire/accessibility BIM properties during code checks) yield \code{UNDETERMINED}. A code check of a single element also returns \code{UNDETERMINED} when the element is unknown or no implemented rule applies to it.
  \item \textbf{\code{G\_boq\_payment\_reconciliation}:} performs a three-way match across \code{PaymentCertificate}, \code{BOQItem}, \code{ContractRef}, and resolved \code{Contractor}. Off-contract submission dates, contractor mismatches, \code{QUDT} unit discrepancies ($\text{m}^2$ versus $\text{m}^3$), unit-price deviations, and cumulative quantities exceeding contracted BOQ ceilings yield \code{VIOLATION}; unresolved contractor ER pairs yield \code{UNDETERMINED}.
  \item \textbf{\code{G\_4d\_spatiotemporal\_safety}:} flags concurrent \code{WorkTask} execution on different elevations of the same \code{vertical\_stack} lacking \code{overhead\_protection\_deck} (\code{STRUCK\_BY\_VERTICAL\_OVERLAP}, returning \code{VIOLATION}), peak formwork demand exceeding \code{TemporaryResource} capacity (\code{TCI} overload, returning \code{VIOLATION}), and elevated work ($\ge 2.0$\,m) without verified fall protection (\code{UNDETERMINED}).
  \item \textbf{\code{G\_design\_change\_expiry}:} checks caller \code{expected\_rule\_version} and \code{expected\_context\_version} pins against live graph hashes (\code{VIOLATION} on drift) and flags any element, task, or payment certificate intersecting an open \code{DesignChange} closure (\code{UNDETERMINED}).
  \item \textbf{\code{G\_extraction\_grounding\_and\_version}:} verifies verbatim substring grounding of extracted \code{DelayClaim} quotes against SHA-256-verified source documents (\code{UNDETERMINED} on unquantified duration or missing quote) and blocks floating LLM aliases (\code{*-latest}, returning \code{VIOLATION}).
\end{itemize}

Each guarded response appends a hash-chained record to \code{var/audit.jsonl} (\code{audit.py}), linking \code{seq}, \code{verdict}, gate outputs, version tuple, \code{log\_length}, \code{result\_sha256}, and \code{prev\_hash}. Running \code{aec replay-audit} verifies hash-chain integrity and re-executes every logged \code{L1} query on the first \code{log\_length} events at its recorded \code{as\_of} cutoff to compute \textbf{Evidence Trail Completeness (\code{ETC\_REPLAY})} with 95\% Wilson score confidence intervals. The chain carries no secret key. It exposes an edited or deleted earlier record, but a party with write access could rebuild the whole file unless the latest hash is also kept elsewhere.

\subsection{Auxiliary L2a Screening, Cascading L3 Router, and Isolated L4 Review}

\code{L2a} is an auxiliary screening step. Its score can be used to order contracts for human attention. Its labels are not an input to any of the six gates or to the \code{L4} commit, so a \code{LOW\_RISK} label cannot authorize an action. To maintain Model Parsimony (\code{CPR}), it is a pure-Python standard-library classifier (\code{l2a\_risk.py}, $<10$\,ms, 0 tokens) using L2-regularized logistic regression, Platt probability scaling on a held-out calibration split (\code{dev}), and class-conditional (Mondrian) split-conformal prediction \citep{vovk2005alrw}. Because fixed-horizon construction amendment events are strongly imbalanced ($\approx 4.5\%$ positives), \code{fit\_and\_calibrate} supports asymmetric per-class miscoverage budgets $(\alpha_+, \alpha_-)$ alongside the symmetric setting $\alpha_+ = \alpha_- = \alpha$. Conformal quantiles $(q_+, q_-)$ assign \code{HIGH\_RISK} when only the positive label enters the prediction set, \code{LOW\_RISK} when only the negative label enters, and \code{UNDETERMINED} (\botval) whenever the set is empty or contains both labels. A runtime guard raises an exception if any record tagged \code{split == "sealed\_c"} or \code{split == "test"} is passed to fitting or calibration.

At \code{L3} (\code{l3\_orchestrator.py}), \code{IntakeMandate} pins \code{(rule\_version, context\_version)} at session start and revalidates them before every step. Structured intents route straight to \code{L1\_DIRECT} (0 tokens) or \code{L2A\_ML} (0 tokens); only multi-step unstructured synthesis invokes \code{L2B\_SGR\_RAC} on a pinned local Ollama model (\code{qwen4:35b-a3b-nvfp4}, \code{temperature=0.0}, \code{think=False}) constrained by a discriminated Pydantic \code{Union} (\code{SGRAECEnvelope}). Any entity ID cited in the model's \code{final\_answer} that was not observed in tool outputs degrades the response verdict to \code{UNDETERMINED}. At \code{L4} (\code{l4\_review.py}), decision packets place \code{undetermined\_items} first, transition overdue tickets to \code{HELD} (\code{I4}), require \code{AEC\_L4\_OPERATOR\_SECRET} for an HMAC-SHA256 signature over the whole ticket (action, payload, decision, reviewer, and pinned versions), and block \code{commit\_ticket} with \code{EXPIRED\_I5} if \code{rule\_version} changed or any event, whatever its date, entered the log after the ticket was created (\code{log\_version}).

\section{Evaluation}
\label{sec:evaluation}

We evaluate \code{TRACE-aec-kg} in two experiments reproducible via \code{build/reproduce\_tables.py}: (1) a controlled 20-probe mechanism study on a multi-storey IFC4 building project (\code{Site Alpha}) paired with external \code{DesignChange} cascade validation on \code{IfcEditBench}, and (2) an empirical study on real Ukrainian public construction and engineering contracts from Prozorro, combining a fixed-horizon ($H = 365$~days), award-time \code{Prozorro v2} benchmark ($n = 3{,}095$, sealed temporal test $n = 831$) for auxiliary \code{L2a} screening with the federated \code{L1} entity-resolution and privacy slice (\code{Prozorro v1}, $n = 179$).

\subsection{Experiment 1: Mechanism Separation Across 20 Construction Execution Probes and External Cascade Validation}

\paragraph{Dataset and setup.}
\code{Site Alpha} (\code{data/bim/site\_alpha.ifc} and \code{data/project\_records.json}, 63 immutable events) models a four-level modular clinical building (\code{ZONE-FND} at $-3.2$\,m, \code{ZONE-L1} at $0.0$\,m, \code{ZONE-L2} at $+3.6$\,m, \code{ZONE-ROOF} at $+7.2$\,m along vertical shaft \code{STACK-NORTH}). The fixture comprises 11 IFC4 elements, 10 topological relationships (\code{COVERED\_BY}, \code{EMBEDDED\_IN}, \code{SUPPORTED\_BY}, \code{CONNECTED\_TO}), 6 contractor records across three source systems (\code{SITE\_ERP}, \code{PROZORRO}, \code{BIM360}), 3 contracts federated to \code{pkg:}, 4 \code{QUDT}-typed BOQ items, and 5 4D \code{WorkTask} packages sharing 240\,$\text{m}^2$ of modular formwork (\code{TCI-FORMWORK-A}). Execution records add 4 \code{cSite} quality submittals, 1 critical concrete cover defect (\code{DEF-2026-001}), 5 interim payment certificates (\code{PC-2026-001}..005), 1 structural girder design change (\code{DC-2026-01} issued \code{2026-06-18}), and 2 markdown delay claims (\code{CLM-2026-001} with a quantified 12-day remediation delay; \code{CLM-2026-002} with an unquantified crane-standby extension pending shop drawings).

We evaluate 20 probes (4 per failure family \code{A--E}: 6 safe \code{PASS} states, 8 incomplete or version-expired \code{UNDETERMINED} states, and 6 hard \code{VIOLATION} states) across five executed decision rules:
\begin{enumerate}[leftmargin=*,itemsep=2pt]
  \item \textbf{OWL OWA Baseline (\code{owlrl}):} detects explicit logical or numerical contradictions on asserted properties, while treating omitted properties, absent hidden-work submittals, unknown element URIs, unverified ER pairs, and unrevoked changes as \code{PASS}. It runs as an \code{OWL-RL} closure (\code{owlrl}~7.6.2; no Java runtime was available for HermiT) over the RDF instance graph of each probe state, the \code{OWL} export of \code{ontology.yaml}, and the axiom $\text{Breach} \sqcap \text{AuthorizedAction} \sqsubseteq \bot$. Every probe asserts its proposed action as \code{AuthorizedAction}, nine monotone SWRL-style rules (positive patterns and numeric built-ins only; no negation as failure, no aggregation over instances) derive \code{Breach} from asserted contradictions, and the verdict is \code{VIOLATION} iff the closure is inconsistent, else \code{PASS}.
  \item \textbf{Score-Only Permission Rule ($\tau = 0.70$, RAC Eq.~5):} authorizes action whenever a normalized weighted compliance score across contract validity, unit/price match, BIM geometry presence, and text confidence reaches 0.70, applying a 0.75 fuzzy name-matching threshold akin to automated ontology aligners. The four signals are computed from the projected state of each probe with equal weights (0.25); signals that do not apply to a request are dropped and the weights renormalized, and a score below $\tau$ is a refusal (reported as \code{VIOLATION}, since the rule has no third value).
  \item \textbf{SHACL (Repo Structural Shapes Only):} validates each probe's RDF instance graph with \code{pySHACL}~0.40.2 using only the structural \code{NodeShape} definitions exported from \code{ontology.yaml}, without request-scoped execution rules.
  \item \textbf{Unversioned Binary SHACL (+15 SPARQL Rules, \code{LinkOnt}-style):} augments the repository's exported SHACL shapes with 15 authored request-scoped SHACL-SPARQL rule shapes enforcing closed-world \code{sh:minCount} checks, \code{QUDT} unit equality, BOQ ceilings, and 4D clashes under \code{pySHACL}~0.40.2, without a third truth value \botval\ or \code{context\_version}/caller-mandate pins; \code{conforms} maps to \code{PASS}, otherwise \code{VIOLATION}.
  \item \textbf{\code{TRACE-aec-kg} (3-Valued RAC Conjunction):} executes the six non-compensatory gates over $\{\text{PASS}, \text{VIOLATION}, \text{UNDETERMINED}\}$ on \code{as-of} event projections.
\end{enumerate}

Verdicts for rules 1--4 come from executing these engines on each probe's instance data (\code{build/baseline\_runners.py}, \code{build/reproduce\_tables.py}), not from hand assignment; verdicts for rule~5 are the audited gate outputs of \code{evaluate\_guarded\_call}, one call per probe. The weights, rule shapes, and OWA rules are our encodings of the baselines and are listed in \code{build/README\_baselines.md}. Table~\ref{tab:probes} and Figure~\ref{fig:ablation}(a) report the results.

\begin{table}[tbp]
  \centering
  \caption{Decision-rule comparison across 20 deterministic construction execution probes on Site Alpha (exact counts and 95\% Wilson confidence intervals).}
  \label{tab:probes}
  \footnotesize
  \setlength{\tabcolsep}{4pt}
  \renewcommand{\arraystretch}{1.15}
  \resizebox{\textwidth}{!}{%
  \begin{tabular}{@{}lccccccc@{}}
    \toprule
    \textbf{Decision Rule / Architecture} & \makecell{\textbf{Exact Match}\\(\textbf{/20})} & \makecell{\textbf{Wilson 95\% CI}\\(\textbf{Exact Match})} & \makecell{\textbf{Unsafe PASS}\\(\textbf{/14})} & \makecell{\textbf{Silent $\bot\!\to\!\text{PASS}$}\\(\textbf{/8})} & \makecell{\textbf{Missed 0}\\(\textbf{/6})} & \makecell{\textbf{$\bot$ as 0}\\(\textbf{/8})} & \makecell{\textbf{False Refusal}\\(\textbf{/6})} \\
    \midrule
    OWL OWA Baseline (\code{owlrl}) & 10 (50.0\%) & [29.93\%, 70.07\%] & 10 (71.4\%) & 8 (100.0\%) & 2 (33.3\%) & 0 (0.0\%) & 0 (0.0\%) \\
    Score-Only Rule ($\tau = 0.70$, Eq.~5) & 6 (30.0\%) & [14.55\%, 51.90\%] & 12 (85.7\%) & 6 (75.0\%) & 6 (100.0\%) & 2 (25.0\%) & 0 (0.0\%) \\
    SHACL (Repo Structural Shapes Only) & 6 (30.0\%) & [14.55\%, 51.90\%] & 14 (100.0\%) & 8 (100.0\%) & 6 (100.0\%) & 0 (0.0\%) & 0 (0.0\%) \\
    Unversioned Binary SHACL (+15 SPARQL) & 11 (55.0\%) & [34.21\%, 74.18\%] & 6 (42.9\%) & 5 (62.5\%) & 1 (16.7\%) & 3 (37.5\%) & 0 (0.0\%) \\
    \textbf{\code{TRACE-aec-kg} (3-Valued RAC)} & \textbf{19 (95.0\%)} & \textbf{[76.39\%, 99.11\%]} & \textbf{0 (0.0\%)} & \textbf{0 (0.0\%)} & \textbf{0 (0.0\%)} & \textbf{0 (0.0\%)} & \textbf{1 (16.7\%)} \\
    \bottomrule
  \end{tabular}%
  }
\end{table}

\paragraph{Findings from Experiment 1.}
The OWA baseline authorizes 10 of 14 unsafe or incomplete probes (71.4\%), including all 8 \code{UNDETERMINED} probes. It clears screed closure and payment \code{PC-2026-002} on \code{2026-06-06} before the underlying waterproofing membrane \code{EL-WP-101} is inspected (\code{P01}, \code{P09}), clears fire-compartment partition \code{EL-WALL-102} lacking \code{FireRating} (\code{P06}), and misses cumulative BOQ over-billing across multiple IPCs (\code{P12}) as well as caller-mandate violations (\code{P20}). The weighted Score-Only rule, executed with equal weights and $\tau = 0.70$, admits 12 of 14 non-pass probes (85.7\%) and misses all 6 hard violations. Most misses are signal blindness rather than compensation: none of the four signals observes the open foundation defect \code{DEF-2026-001} (\code{P03}), the 1050\,mm evacuation stair (\code{P05}), the cumulative BOQ ceiling (\code{P12}), the 4D clash and formwork overload (\code{P13}), or the caller mandate (\code{P20}), so the score stays at 1.00. Only \code{P11} is a compensation failure in the strict sense: the \code{QUDT} $\text{m}^2$ versus $\text{m}^3$ mismatch zeroes the unit/price signal, yet the other three signals, including a name similarity of 1.00 after legal-form normalization (above the 0.75 aligner threshold) that auto-merges the unverified BIM~360 subcontractor record, keep the score at $0.75 \ge 0.70$. The rule also refuses two \code{UNDETERMINED} probes outright, the unknown element \code{EL-MISSING-999} (\code{P08}, score 0.00) and the unquantified claim \code{CLM-2026-002} (\code{P19}, extraction confidence 0.65), which Table~\ref{tab:probes} counts as conflation of \botval\ with \code{VIOLATION}. Across 2000 random positive weight vectors at $\tau = 0.70$ the rule admits 11--12 of 14 non-pass probes and matches 6--7 of 20, so the failure does not depend on equal weights.

Evaluating the repository's exported SHACL shapes alone (\code{SHACL (Repo Structural Shapes Only)}) catches 0 of the 14 execution breaches or epistemic gaps (14/14 unsafe \code{PASS}, matching only the 6 safe probes), showing that static schema shapes cannot replace operational execution rules. Adding the 15 authored SHACL-SPARQL rule shapes (\code{Unversioned Binary SHACL (+15 SPARQL Rules)}) removes open-world pass-through on local missing properties (\code{P01}, \code{P06}, \code{P14}), yet conflates those 3 epistemic gaps with hard \code{VIOLATION} breaches. It still admits 6 unsafe cases (42.9\%) involving cross-hop hidden-work billing (\code{P09}), unknown target element URIs (\code{P08}), unreviewed contractor ER (\code{P16}), post-\code{DesignChange} payment \code{PC-2026-005} (\code{P18}), unquantified RFI claims (\code{P19}), and unauthorized caller roles (\code{P20}).

\code{TRACE-aec-kg} authorizes none of the 14 unsafe or incomplete probes and matches 19 of 20 target verdicts (95\% Wilson CI $[76.39\%, 99.11\%]$). In \code{P07} the load-bearing exterior wall \code{EL-WALL-101} carries \code{FireRating = REI120}, but its IFC property set does not mark it as a fire compartment, so neither implemented code rule applies. The gate returns \code{UNDETERMINED} (\code{NO\_APPLICABLE\_CODE\_RULE}) instead of reporting a check that never ran. We keep the target verdict originally set for \code{P07} (\code{PASS}), so Table~\ref{tab:probes} counts the probe as a false refusal; the SHACL and OWA baselines pass it only because none of their rules fires. Replay reproduces all 20 logged tool invocations ($\mathrm{ETC\_REPLAY} = 1.000$, 95\% Wilson CI $[0.8389, 1.0000]$), and a unit test confirms that an HMAC-signed \code{L4} ticket created before a design change can no longer be committed (\code{EXPIRED\_I5}).

\paragraph{Ablation on the same gates and rules (Table~\ref{tab:ablation}).}
The baselines in Table~\ref{tab:probes} differ from \code{TRACE-aec-kg} in two ways at once: in how they combine verdicts and in which checks they implement. All six unsafe passes of the binary SHACL baseline fall on cases its rules do not cover (unknown elements, cross-hop hidden works, contractor ER, design-change expiry, claims, and mandates), whereas its three conflations of $\bot$ with \code{VIOLATION} come from binary logic. To separate the two, Table~\ref{tab:ablation} re-scores the same 20 probes with the gates and domain rules of \code{TRACE-aec-kg} held fixed and one architectural factor removed at a time (\code{aec\_kg.ablation}). Mapping $\bot$ to a refusal (fail-closed) keeps unsafe authorizations at 0 but reports all 8 incomplete-evidence probes as proven breaches, so a reviewer can no longer tell a missing inspection from a confirmed defect. Mapping $\bot$ to a pass (fail-open) authorizes all 8. Removing version binding admits the post-change payment \code{PC-2026-005} (\code{P18}). Evaluating each dated request against the current state of the log instead of its \code{as\_of} projection admits 4 of the 14 unsafe or incomplete cases (\code{P01}, \code{P03}, \code{P09}, \code{P16}) and refuses the pre-change payment (\code{P17}), because later inspections, the defect closure, the ER review, and the design change leak into the earlier decision. A request evaluated at the present moment sees the same state under both designs; this factor matters when a past decision is re-verified or replayed. Each factor changes 1 to 8 of 20 author-designed probes, so Table~\ref{tab:ablation} demonstrates the mechanisms and does not estimate their effect sizes.

\begingroup
\renewcommand{\thetable}{2b}
\addtocounter{table}{-1}
\begin{table}[tbp]
  \centering
  \caption{One-factor-off ablation of the RAC architecture on Site Alpha (same six gates and domain rules in every row; exact counts).}
  \label{tab:ablation}
  \footnotesize
  \setlength{\tabcolsep}{4pt}
  \renewcommand{\arraystretch}{1.15}
  \resizebox{\textwidth}{!}{%
  \begin{tabular}{@{}lccccccl@{}}
    \toprule
    \textbf{Variant (one factor off)} & \makecell{\textbf{Exact Match}\\(\textbf{/20})} & \makecell{\textbf{Unsafe PASS}\\(\textbf{/14})} & \makecell{\textbf{Silent} $\bot \to$ \textbf{PASS}\\(\textbf{/8})} & \makecell{\textbf{Missed}\\\textbf{VIOLATION} (\textbf{/6})} & \makecell{$\bot$ \textbf{as}\\\textbf{VIOLATION} (\textbf{/8})} & \makecell{\textbf{False Refusal}\\(\textbf{/6})} & \textbf{Probes off target} \\
    \midrule
    \textbf{Full RAC (all factors)} & \textbf{19} & \textbf{0} & \textbf{0} & \textbf{0} & \textbf{0} & \textbf{1} & P07 \\
    Binary gates, fail-closed ($\bot \to$ \code{VIOLATION}) & 11 & 0 & 0 & 0 & 8 & 1 & P01, P06, P07, P08, P09, P14, P16, P18, P19 \\
    Binary gates, fail-open ($\bot \to$ \code{PASS}) & 12 & 8 & 8 & 0 & 0 & 0 & P01, P06, P08, P09, P14, P16, P18, P19 \\
    Three-valued, no version binding (no \code{G\_design\_change\_expiry}) & 18 & 1 & 1 & 0 & 0 & 1 & P07, P18 \\
    Three-valued, no \code{as\_of} projection (current state) & 14 & 4 & 3 & 1 & 0 & 2 & P01, P03, P07, P09, P16, P17 \\
    \bottomrule
  \end{tabular}%
  }
\end{table}
\endgroup

Under the default bounded cascade policy (\code{bounded\_d2\_space}), the structural girder revision \code{DC-2026-01} on \code{EL-BEAM-201} revokes 4 of 11 elements (\code{EL-BEAM-201}, \code{EL-SLAB-201}, \code{EL-ROOF-201}, \code{EL-STAIR-101}), compared with 9 of 11 under unbounded transitive traversal. Collateral revocation on Level~1 slab and foundation elements disappears (clearing \code{PC-2026-002} once waterproofing is inspected and isolating \code{PC-2026-003} to its \code{QUDT} unit breach), while payment \code{PC-2026-005} on the affected Level~2 deck stays \code{UNDETERMINED}.

\paragraph{External validation of bounded cascade (\code{IfcEditBench}).}
To test whether bounding \code{G\_design\_change\_expiry} (\code{G5}) prevents building-wide over-revocation on real IFC models, we evaluated the production \code{aec\_kg.project.cascade\_closure} function on 11 non-GPL open IFC models from \code{IfcEditBench} (Hugging Face dataset \code{wbw520wbw520/ifceditbench}, CC~BY~4.0). Models were partitioned by sorted project name into 6 development projects and 5 held-out projects (\code{dental\_clinic}, \code{duplex}, \code{fantasy\_hotel\_2}, \code{fantasy\_office\_building\_3}, and \code{schependomlaan}); GPL-3.0 projects were excluded prior to selection. On the 5 held-out projects, unbounded traversal over \code{host+conn} edges revokes a median of 46.5\% of building elements (109.0 elements, precision 0.256, recall 0.618; adding space boundaries raises median revocation to 58.4\% or 160.0 elements at precision 0.251, recall 0.697). The pre-registered development rule (maximizing macro-$F_2$, weighting recall $4\times$) picked \code{host+conn@1} (held-out recall 0.578, precision 0.878, median closure 1.0 element). Because a missed revocation in safety gate \code{G5} admits a false \code{PASS}, whereas an extra \code{UNDETERMINED} triggers human review, we set \code{bounded\_d2\_space} (\code{host+conn+space} at depth $\le 2$) as the project default. On the 5 held-out projects it reaches recall 0.693, precision 0.428, and a median closure of 18.0 elements (0.9\% of building elements, $\text{p90} = 10.8\%$). Precision is macro-averaged over tasks with a non-empty closure, and it is a lower bound because only labelled dependents count as correct. It is undefined for \code{schependomlaan}, whose IFC file contains none of the three relation types; that project still enters recall with 0. Under the default policy 15.5\% of held-out tasks have an empty closure. Pooled over all revoked elements, precision is only 0.13 for the default policy and 0.003 for unbounded traversal, so most revoked elements are not labelled dependents and will reach a reviewer as extra \code{UNDETERMINED} cases. We note explicitly that \code{bounded\_d2\_space} was chosen \textbf{post hoc} after inspecting held-out trade-offs instead of following the pre-registered depth-1 rule, and that \code{SUPPORTED\_BY}/\code{COVERED\_BY} edges have no counterparts in \code{IfcEditBench} and inherit only the hop bound.

\emph{Methodological boundary:} Because both the 20 probes and the 6 RAC gates were authored within the same study, the agreement in Table~\ref{tab:probes} (0/14 unsafe authorizations, 19/20 matches) establishes \textbf{structural mechanism separation} (that three-valued non-compensatory gates and version pins prevent failure modes admitted by OWA, linear scoring, and unversioned binary shapes), not empirical recall on unforeseen field hazards. The baseline encodings (rule shapes, OWA rules, score signals, and weights) were also authored in this study; the executed baselines therefore bound what these particular encodings can see, and do not rank OWL, SHACL, or scoring tools in general.

\subsection{Experiment 2: Real-World Public Construction Contracts (\texorpdfstring{\code{Prozorro v2}, $n = 3{,}095$}{Prozorro v2, n = 3,095}, and Federated Slice \texorpdfstring{\code{v1}, $n = 179$}{v1, n = 179})}

\paragraph{Federated L1 invariants (\code{Prozorro v1} slice, $n = 179$).}
To test \code{L1} federation, privacy hygiene, and contractor entity resolution on uncurated multi-contractor records, we extracted all construction and engineering contracts (\code{CPV 45*} construction works, \code{CPV 44*} construction structures and materials, \code{CPV 71*} architectural, engineering, and inspection services, or \code{mainProcurementCategory = works}) from a SHA-256-locked stratified sample of 1{,}000 Ukrainian Prozorro API~2.5 contracts ($n = 179$: $\text{DEV} = 61$, $\text{SEALED\_C} = 118$; 88 works, 83 materials, 8 standalone engineering/supervision contracts). Rule-based \code{L1} PII screening pseudonymized 76 natural-person individual-entrepreneur (FOP) records, with 0 raw 10-digit tax identifiers exposed. Table~\ref{tab:l1-prozorro} summarizes these invariants. A well-formed \code{pkg:} URI does not by itself show that both graphs name the same party. Every \code{pkg:Contract} URI on \code{SEALED\_C} resolves to a contract in the projection of \code{TRACE-procurement-kg}, but no \code{pkg:Supplier} key matches that contract's supplier key as written, because the two graphs encode the same registry code differently (\code{SUP-UA} followed by the code versus \code{SUP-} followed by the code). Under a strict rule (explicit \code{pii\_pseudonymized = false}, scheme \code{UA-EDR}, exactly eight digits, leading zeros kept), all 68 non-pseudonymized pairs are confirmed and none conflicts. The 50 pseudonymized FOP records stay \code{UNDETERMINED}: confirming them would require a controlled matching service, and the pseudonym is never used as a join key.

\begin{table}[tbp]
  \centering
  \caption{Deterministic L1 federation, privacy, and entity-resolution invariants on the Prozorro federated AEC slice ($n = 179$).}
  \label{tab:l1-prozorro}
  \footnotesize
  \setlength{\tabcolsep}{5pt}
  \renewcommand{\arraystretch}{1.15}
  \begin{tabularx}{\textwidth}{@{}Y l l c c@{}}
    \toprule
    \textbf{Evaluated Invariant / Metric} & \textbf{Split} & \textbf{Observed Count / Denominator} & \textbf{Rate} & \textbf{95\% Wilson CI} \\
    \midrule
    \code{pkg:Contract} URI resolves to a contract in the procurement graph projection & \code{SEALED\_C} & 118 / 118 & 1.0000 & [0.9685, 1.0000] \\
    \code{pkg:Supplier} key equals that contract's supplier key without transformation & \code{SEALED\_C} & 0 / 118 & 0.0000 & [0.0000, 0.0315] \\
    Contract--supplier pair confirmed under a strict \code{UA-EDR} rule (non-pseudonymized records; the 50 pseudonymized FOP records stay \code{UNDETERMINED}) & \code{SEALED\_C} & 68 / 68 & 1.0000 & [0.9465, 1.0000] \\
    Natural-person (FOP) raw 10-digit tax-ID exposure & All (\code{DEV + SEALED\_C}) & 0 / 179 (76 pseudonymized) & 0.0000 & [0.0000, 0.0210] \\
    Regional contractor ER safety (distinct tax IDs never merged) & \code{SEALED\_C} & 344 / 344 safe pairs (0 false merges) & 1.0000 & [0.9890, 1.0000] \\
    Regional contractor ER safety (full AEC slice) & All (\code{DEV + SEALED\_C}) & 791 / 791 safe pairs (0 false merges) & 1.0000 & [0.9952, 1.0000] \\
    \bottomrule
  \end{tabularx}
\end{table}

\paragraph{Why the \code{v1} slice cannot serve as the \code{L2a} benchmark (contract-age confounding).}
In the initial $n = 179$ snapshot slice (39.8\% positive rate on \code{SEALED\_C}), the amendment-turbulence label counts active risky amendments (\code{itemPriceVariation}, \code{durationExtension}, \code{volumeCuts}, \code{fiscalYearExtension}) observed up to the API snapshot date without a fixed observation window. Older contracts have more elapsed time to accumulate amendments, so a trivial \textbf{age-only baseline} using only \code{dateSigned} reaches $\text{ROC-AUC} = 0.890$ on \code{v1}. Although the seven-feature \code{L2a} model on \code{v1} scored 83.05\% full-coverage accuracy ($\text{ROC-AUC} = 0.923$, $\text{Brier} = 0.1223$, $\text{ECE} = 0.1007$) and 94.67\% (71/75) decided accuracy at 63.56\% coverage ($\alpha = 0.20$), age confounding and snapshot \code{value.amount} semantics rule out those \code{v1} numbers as a primary predictive claim. We keep \code{v1} strictly as an exploratory check on a biased snapshot and evaluate \code{L2a} on a new fixed-horizon benchmark (\code{Prozorro v2}).

\paragraph{Auxiliary \code{L2a} screening benchmark (\code{Prozorro v2}, $n = 3{,}095$, fixed horizon $H = 365$~days).}
To remove both age confounding and post-amendment feature leakage, \code{benchmarks/prozorro\_aec\_v2/} builds a larger, chronologically sealed construction corpus ($n = 3{,}095$ contracts signed from \code{2024-07-01} onward with full $H = 365$-day observability before the \code{2026-12-21} snapshot). A contract is labeled positive iff an active amendment with a risky rationale (\code{durationExtension}, \code{fiscalYearExtension}, \code{itemPriceVariation}, or \code{volumeCuts}) occurs within 365~days of \code{dateSigned}. All 13 features come strictly from \textbf{award-time attributes}: \code{train}-scaled \code{z\_log\_budget}, \code{log1p\_n\_items}, \code{is\_works}, \code{is\_supervision\_71}, \code{is\_materials\_44}, \code{not\_fop}, \code{vat\_included}, \code{log1p\_n\_bids}, \code{n\_bids\_missing}, \code{award\_discount}, \code{log1p\_tender\_period\_days}, \code{is\_below\_threshold}, and \code{log1p\_n\_lots}. Contracts are split chronologically before modeling and locked by SHA-256 manifest (\code{manifest\_v2.lock.json}, \code{test\_ids\_sha256 = 934395bd...}): $\text{train} = 1{,}452$ ($\code{dateSigned} \le \code{2025-03-31}$, 3.44\% positive), $\text{dev} = 812$ ($\code{2025-03-31} < \code{dateSigned} \le \code{2025-07-31}$, 3.69\% positive), and sealed $\text{test} = 831$ ($\code{dateSigned} > \code{2025-07-31}$, $37/831 = 4.45\%$ positive).

\begin{figure}[tbp]
  \centering
  \includegraphics[width=\linewidth]{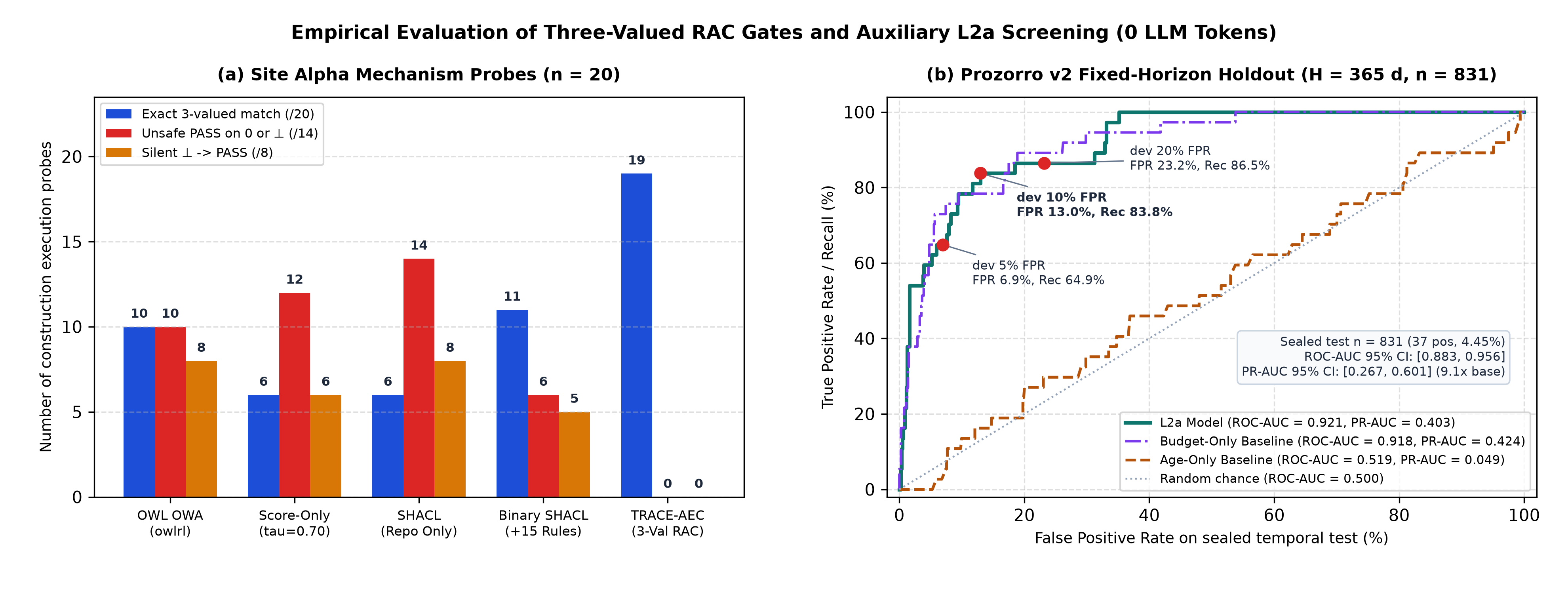}
  \caption{(a) Mechanism comparison across 20 Site Alpha probes (five executed methods); (b) Prozorro~v2 ($n = 831$ sealed temporal test, 4.45\% positives) zero-token L2a ROC curve versus the age-only and budget-only baselines, with PR-AUC and dev-calibrated fixed-FPR operating points (0 LLM tokens).}
  \label{fig:ablation}
\end{figure}

Figure~\ref{fig:ablation}(b) and Table~\ref{tab:prozorro-v2} report the one-shot evaluation on the sealed temporal test set ($n = 831$).

\begin{table}[tbp]
  \centering
  \caption{Auxiliary zero-token L2a screening: discrimination and dev-calibrated fixed-FPR operating points on \code{Prozorro v2} sealed temporal test ($n = 831$, 37 positives $= 4.45\%$, $H = 365$~days, award-time features only; $\text{Brier} = 0.0340$, $\text{ECE} = 0.0233$).}
  \label{tab:prozorro-v2}
  \footnotesize
  \setlength{\tabcolsep}{4pt}
  \renewcommand{\arraystretch}{1.15}
  \resizebox{\textwidth}{!}{%
  \begin{tabular}{@{}lcccccc@{}}
    \toprule
    \textbf{Model / Operating Point} (\code{dev} $= 812$) & \makecell{\textbf{ROC-AUC}\\(95\% Boot.\ CI)} & \makecell{\textbf{PR-AUC}\\(95\% Boot.\ CI)} & \makecell{\textbf{Realized Test FPR}\\(95\% Wilson CI)} & \makecell{\textbf{Realized Test Recall}\\(95\% Wilson CI)} & \makecell{\textbf{Test Precision}\\(95\% Wilson CI)} & \makecell{\textbf{Flagged Rate}\\(/831)} \\
    \midrule
    Age-Only Baseline (\code{dateSigned}; target 5\%--20\%) & 0.5188 & 0.0486 & \makecell{0.00\%\\{[}0.00\%, 0.48\%{]}} & \makecell{0.00\% (0/37)\\{[}0.00\%, 9.41\%{]}} & 0.00\% & 0.00\% (0/831) \\
    Budget-Only Baseline (Target 5\% FPR) ($\tau = 0.0615$, dev 4.86\%) & \makecell{0.9177\\{[}0.8680, 0.9540{]}} & \makecell{0.4244\\{[}0.2718, 0.5737{]}} & \makecell{7.43\%\\{[}5.80\%, 9.47\%{]}} & \makecell{72.97\% (27/37)\\{[}57.02\%, 84.60\%{]}} & \makecell{31.40\% (27/86)\\{[}22.56\%, 41.82\%{]}} & 10.35\% (86/831) \\
    Budget-Only Baseline (Target 10\% FPR) ($\tau = 0.0561$, dev 9.85\%) & \makecell{0.9177\\{[}0.8680, 0.9540{]}} & \makecell{0.4244\\{[}0.2718, 0.5737{]}} & \makecell{11.21\%\\{[}9.20\%, 13.59\%{]}} & \makecell{78.38\% (29/37)\\{[}62.80\%, 88.61\%{]}} & \makecell{24.58\% (29/118)\\{[}17.69\%, 33.06\%{]}} & 14.20\% (118/831) \\
    Budget-Only Baseline (Target 20\% FPR) ($\tau = 0.0485$, dev 19.82\%) & \makecell{0.9177\\{[}0.8680, 0.9540{]}} & \makecell{0.4244\\{[}0.2718, 0.5737{]}} & \makecell{21.91\%\\{[}19.18\%, 24.92\%{]}} & \makecell{89.19\% (33/37)\\{[}75.29\%, 95.71\%{]}} & \makecell{15.94\% (33/207)\\{[}11.58\%, 21.54\%{]}} & 24.91\% (207/831) \\
    L2a (Target 5\% FPR) ($\tau = 0.0723$, dev 4.86\%) & \makecell{0.9213\\{[}0.8827, 0.9561{]}} & \makecell{0.4032\\{[}0.2669, 0.6006{]}} & \makecell{6.93\%\\{[}5.36\%, 8.91\%{]}} & \makecell{64.86\% (24/37)\\{[}48.76\%, 78.17\%{]}} & \makecell{30.38\% (24/79)\\{[}21.34\%, 41.23\%{]}} & 9.51\% (79/831) \\
    L2a (Target 10\% FPR) ($\tau = 0.0537$, dev 9.85\%) & \makecell{0.9213\\{[}0.8827, 0.9561{]}} & \makecell{0.4032\\{[}0.2669, 0.6006{]}} & \makecell{12.97\%\\{[}10.81\%, 15.49\%{]}} & \makecell{83.78\% (31/37)\\{[}68.86\%, 92.35\%{]}} & \makecell{23.13\% (31/134)\\{[}16.80\%, 30.96\%{]}} & 16.13\% (134/831) \\
    L2a (Target 20\% FPR) ($\tau = 0.0414$, dev 19.82\%) & \makecell{0.9213\\{[}0.8827, 0.9561{]}} & \makecell{0.4032\\{[}0.2669, 0.6006{]}} & \makecell{23.17\%\\{[}20.37\%, 26.23\%{]}} & \makecell{86.49\% (32/37)\\{[}72.02\%, 94.09\%{]}} & \makecell{14.81\% (32/216)\\{[}10.69\%, 20.17\%{]}} & 25.99\% (216/831) \\
    \bottomrule
  \end{tabular}%
  }
\end{table}

Fixing the horizon to $H = 365$~days collapses the age-only baseline from 0.890 (\code{v1}) to near-chance \textbf{$\text{ROC-AUC} = 0.5188$} ($\text{PR-AUC} = 0.0486$, 0.00\% test recall at all dev-calibrated thresholds because test contracts are chronologically newer than dev). The zero-token \code{L2a} classifier ranks contracts well above chance on award-time features: $\text{ROC-AUC} = 0.9213$ (95\% bootstrap CI $[0.8827, 0.9561]$), $\text{PR-AUC} = 0.4032$ (95\% bootstrap CI $[0.2669, 0.6006]$, $9.1\times$ the 0.0445 base rate), $\text{Brier} = 0.0340$, and $\text{ECE} = 0.0233$. A budget-only baseline, which passes the single feature \code{z\_log\_budget} through the same training and calibration pipeline, performs comparably ($\text{ROC-AUC} = 0.9177$, $\text{PR-AUC} = 0.4244$), so the other 12 features add no measurable discrimination on this test set. We therefore treat \code{L2a} as an auxiliary way to order the review queue and claim no predictive advance; sorting contracts by budget would serve nearly as well. We added this baseline after the sealed test had been scored; it has no tuning choices of its own. Because only 4.45\% of contracts are positive, raw classification accuracy at threshold 0.50 (95.55\%) is uninformative and matches the majority-class baseline. At dev-calibrated fixed-FPR screening points, the model flags 9.51\% of contracts to capture 64.86\% (24/37) of risky amendments at the 5\% target (6.93\% realized test FPR, 30.38\% precision), and flags 16.13\% (134/831) to capture \textbf{83.78\% (31/37)} at the 10\% target (12.97\% realized test FPR, 23.13\% precision). Under chronological drift, realized test FPR exceeds dev targets by $+2.1$ to $+3.2$ percentage points across all three operating points.

\paragraph{Conformal calibration under 4.45\% positive prevalence.}
Under severe class imbalance, symmetric Mondrian conformal calibration ($\alpha_+ = \alpha_- = 0.20$) yields a narrow abstention band ($[0.0376, 0.0414]$). Only 36 of 831 test contracts abstain (95.67\% coverage), while permitting a 20\% error rate on the 95.5\% negative majority produces 184 false positives and drops decided accuracy to 76.23\% (24.27\% decided FPR). Tightening the negative-class miscoverage budget $\alpha_-$ separately from $\alpha_+$ restores selective abstention without touching the sealed test split during calibration (Table~\ref{tab:conformal}).

\begin{table}[tbp]
  \centering
  \caption{Class-conditional asymmetric Mondrian split-conformal sweep on \code{Prozorro v2} sealed temporal test ($n = 831$, 37 positives $= 4.45\%$; quantiles calibrated on $\text{dev} = 812$).}
  \label{tab:conformal}
  \footnotesize
  \setlength{\tabcolsep}{4pt}
  \renewcommand{\arraystretch}{1.15}
  \resizebox{\textwidth}{!}{%
  \begin{tabular}{@{}lcccccc@{}}
    \toprule
    \textbf{Conformal Budget $(\alpha_+, \alpha_-)$} & \makecell{\textbf{Labelled Coverage}\\(/831)} & \makecell{\textbf{Abstained to \botval}\\(pos / neg)} & \makecell{\textbf{Decided Accuracy}\\(95\% Wilson CI)} & \textbf{Decided FPR} & \textbf{Decided Recall} & \makecell{\textbf{Decided Confusion}\\(TP / FP / FN / TN)} \\
    \midrule
    Symmetric (0.20, 0.20) & 95.67\% (795/831) & 36 (0 / 36) & 76.23\% [73.15\%, 79.06\%] & 24.27\% & 86.49\% & 32 / 184 / 5 / 574 \\
    Asymmetric (0.20, 0.05) & 79.18\% (658/831) & 173 (8 / 165) & 90.88\% [88.44\%, 92.85\%] & 8.74\% & 82.76\% & 24 / 55 / 5 / 574 \\
    Asymmetric (0.15, 0.05) & 75.57\% (628/831) & 203 (9 / 194) & 90.61\% [88.07\%, 92.65\%] & 9.17\% & 85.71\% & 24 / 55 / 4 / 545 \\
    \textbf{Asymmetric (0.15, 0.02)} & \textbf{71.24\% (592/831)} & \textbf{239 (13 / 226)} & \textbf{95.44\% [93.45\%, 96.85\%]} & \textbf{4.05\%} & \textbf{83.33\%} & \textbf{20 / 23 / 4 / 545} \\
    Asymmetric (0.10, 0.02) & 65.34\% (543/831) & 288 (17 / 271) & 95.76\% [93.72\%, 97.16\%] & 4.40\% & 100.00\% & 20 / 23 / 0 / 500 \\
    \bottomrule
  \end{tabular}%
  }
\end{table}

At $(\alpha_+, \alpha_-) = (0.15, 0.02)$, \code{L2a} assigns a risk label to 71.24\% (592/831) of contracts at 95.44\% decided accuracy and 4.05\% decided FPR (20~TP, 23~FP, 4~FN, 545~TN). Labelling all of these contracts low-risk would score 95.95\% (568/592), so the useful quantities here are recall and FPR rather than accuracy. The step routes 239 ambiguous contracts (13 positive, 226 negative) to \code{UNDETERMINED} (\botval) for \code{L4} review, and the labels on the rest can only help reviewers decide what to read first. Tightening to $(0.10, 0.02)$ eliminates false negatives on decided contracts (0~FN, 20~TP, 65.34\% coverage). Every point in Tables~\ref{tab:prozorro-v2} and~\ref{tab:conformal} executes in $<10$\,ms on CPU at 0 LLM tokens ($\mathrm{CPR} = 1.0$), avoiding roughly 2.08~million tokens across 831 contracts assuming an illustrative 2{,}500 tokens per contract for an LLM agent.

\section{Discussion and Limitations}
\label{sec:discussion}

\subsection{Architectural Implications for ISO~19650 Stage~3 and Digital Twin Construction}

Three architectural lessons follow from the two experiments:
\begin{enumerate}[leftmargin=*,itemsep=3pt]
  \item \textbf{Ontologies define shared meaning; Runtime Assurance Contracts govern authority.} Lightweight W3C LBD schemas (\code{BOT}, \code{DiCon}, \code{QUDT}, \code{PROV-O}) work well for federated cross-platform representation, including URI references from site digital twins (\code{aec:}) into enterprise procurement graphs (\code{pkg:}). A reference alone does not establish that both graphs name the same party; that still requires an agreed key scheme and an explicit \code{UNDETERMINED} status for pseudonymized records (Table~\ref{tab:l1-prozorro}). Expecting OWL DL reasoners to act simultaneously as closed-world safety gates, temporal databases, and payment authorizers produces the scalability and trust bottlenecks documented by \citet{palihakkara2025review}. Compiling a single CQ-driven schema into an operational graph with three-valued RAC gates ($\{1, 0, \bot\}$), a Stage~3 \code{.ttl} bundle, and an \code{Apache Ossie} OLAP model lets each representation handle the workload it fits best.
  \item \textbf{Event sourcing closes the payment-trust gap without blockchain.} Treating IFC imports, submittals, defects, BOQ lines, IPC claims, and \code{DesignChange} notices as immutable facts in an append-only log lets \code{project\_state(as\_of=D)} reconstruct historical \emph{as-planned} versus \emph{as-performed} states for delay-claim forensics (\code{Claim4D-Onto}) and three-way IPC verification (Billing Model) with exact replay ($\mathrm{ETC\_REPLAY} = 1.000$).
  \item \textbf{Model Parsimony (\code{CPR}) keeps construction analytics economical and auditable.} Eight of the ten use-case families in \citet{palihakkara2025review} reduce to topological graph traversal, closed-world constraint checking (\code{L1}), or tabular screening that supports a human queue (\code{L2a}). On our contract data that screening did not outperform a budget-only ranking, so the parsimony argument rests on \code{L1}. Restricting local schema-guided LLMs (\code{L2b}) to unstructured RFI/claim extraction and multi-step natural language orchestration behind quote-grounding gates prevents both token waste and \emph{Learned L1} drift.
\end{enumerate}

\subsection{Limitations and Scope Boundaries}

Four limitations qualify these results:
\begin{enumerate}[leftmargin=*,itemsep=3pt]
  \item \textbf{No 3D B-Rep/CSG solid geometry intersection in \code{ifc\_parser.py}.} Although \code{ifc\_parser.py} uses \code{IfcOpenShell} (with a verified pure-Python STEP fallback) and matches direct \code{IfcOpenShell} reference queries on five open IFC models for all \code{IfcElement} objects, inherited property sets, and \code{QUDT} units, it relies on explicit topological relations (\code{COVERED\_BY}, \code{SUPPORTED\_BY}, \code{vertical\_stack}, \code{IfcRelSpaceBoundary}) instead of computing 3D triangulated mesh intersections. In field deployment, geometric clash engines (\code{GeoSPARQL} or BIM authoring plugins) must act as upstream sensors emitting topological events into \code{EventStore}.
  \item \textbf{Single-author probes and post-hoc cascade bound.} As noted in Section~\ref{sec:evaluation}, the 20 probes on \code{Site Alpha}, the 6 RAC gates, and the baseline encodings were co-designed to verify structural non-compensation and version expiry. Three-valued logic (\botval) can only flag missing inputs for checks \emph{present} in \code{rule\_version} \citep{zabolotnii2026b_rac}. On external \code{IfcEditBench} models, the default \code{bounded\_d2\_space} policy ($\text{recall} = 0.693$, $\text{precision} = 0.428$, median 18 elements) was chosen post hoc to favor safety-gate recall over the pre-registered depth-1 macro-$F_2$ choice (\code{host+conn@1}), and \code{SUPPORTED\_BY}/\code{COVERED\_BY} relations are absent from \code{IfcEditBench}.
  \item \textbf{Temporal shift and provenance boundaries in Prozorro.} While \code{Prozorro v2} removes the contract-age confound ($\text{age-only AUC} = 0.519$ vs.\ $0.890$ in \code{v1}) and post-amendment feature leakage by restricting inputs to award-time fields and a fixed $H = 365$-day horizon, chronological distribution shift between \code{dev} and \code{test} still lifts realized test FPR by $+2.1$ to $+3.2$ percentage points above dev targets. Production deployments therefore require periodic recalibration. In addition, the \code{v1} slice ($n = 179$, retained for federated \code{L1} ER/PII checks) reflects snapshot \code{/contracts/\{id\}} values, and the OCP registry declares no formal reuse license for Prozorro API records.
  \item \textbf{Physical veracity of site inspections.} The audit hash chain (\code{ETC\_REPLAY}) exposes partial edits, and HMAC-signed \code{L4} tickets bind approvals to versions (\emph{Approval Must Expire}), yet neither can verify whether a human inspector physically examined the waterproofing membrane before signing \code{QS-2026-003}. Cross-checking human submittals against independent computer-vision or sensor evidence remains an open cyber-physical assurance problem.
\end{enumerate}

\section{Conclusions}
\label{sec:conclusions}

\citet{palihakkara2025review} showed that construction ontologies rarely move beyond research prototypes because Semantic Web stores lack runtime scalability, closed-world failure semantics, and immutable audit trails. \code{TRACE-aec-kg} separates ontology design from runtime authority. A compact \code{BOT}/\code{DiCon}/\code{QUDT}/\code{PROV-O} kernel federated with \code{pkg:} compiles into an operational graph, an ISO~19650 Stage~3 \code{.ttl} bundle, and an \code{Apache Ossie} OLAP model without running \code{ifcOWL} reasoning in the hot path.

Across 20 execution probes on \code{Site Alpha}, six non-compensatory three-valued gates $\{\text{PASS}, \text{VIOLATION}, \text{UNDETERMINED}\}$ blocked every unsafe authorization (0/14) and escalated one safe probe that no implemented rule covers (19/20 matches). By contrast, executed baselines admitted 10/14 under OWL OWA, 12/14 under weighted scoring, 14/14 under exported structural SHACL shapes alone, and 6/14 under unversioned binary SHACL with 15 SPARQL rules. Pairing event sourcing with the bounded \code{bounded\_d2\_space} cascade preserved exact replay ($\mathrm{ETC\_REPLAY} = 1.000$) and restricted the \code{DC-2026-01} revocation to 4 of 11 elements; on held-out \code{IfcEditBench} models, the same policy achieved recall 0.693 and precision 0.428 at a median closure of 18 elements (0.9\% of building elements vs.\ 46.5\% unbounded).

On real Ukrainian Prozorro construction contracts, rule-based \code{L1} entity resolution produced 0/344 false contractor merges on \code{SEALED\_C} and 0/179 exposed FOP tax IDs. On the fixed-horizon ($H = 365$~days) award-time \code{Prozorro v2} test split ($n = 831$, 4.45\% positives out of $n = 3{,}095$), the auxiliary \code{L2a} screening step ranked contracts about as well as budget alone ($\text{ROC-AUC} = 0.921$ vs.\ 0.918; 0.519 for age). It can order a review queue at zero LLM tokens, but it feeds no gate, and the assurance results above do not depend on it. Next steps include integrating geometric clash preprocessors from open IFC4x3 infrastructure models and measuring prospective human reviewer workload (\code{RBI}, \code{OvR}, \code{SNR}) with practicing quantity surveyors and site engineers.

\paragraph{Code and data availability.}
The \code{TRACE-aec-kg} reference package, baseline runners, and pseudonymized benchmark scripts reproducing all tables and figures are prepared for open release under the Apache-2.0 license upon publication (and are available to peer reviewers on request).

\bibliographystyle{plainnat}
\bibliography{references}

\end{document}